\documentclass[12pt]{article}
\usepackage{graphicx} 
\usepackage{amsmath,amssymb}
\usepackage{booktabs}
\usepackage{multirow}
\usepackage[margin=1.0in]{geometry}
\usepackage[numbers]{natbib}
\usepackage{hyperref}

\newcommand{\R}{\mathbf{R}}

\title{AveViM: Multi-View Virtual Logit Matching for Out-of-Distribution Detection in Uranium Ore Concentrate Analysis}
\author{%
  Jakob Johnson\textsuperscript{1,2} \qquad Tolga Tasdizen\textsuperscript{2,3}\\[1em]
  \parbox{0.95\textwidth}{\centering\small
    \textsuperscript{1}Information Sciences Group (CAI-3), Computing, Algorithms, and Inference Division,\\
    Los Alamos National Laboratory, Los Alamos, NM 87545, USA\\[0.4em]
    \textsuperscript{2}Scientific Computing and Imaging Institute, University of Utah,\\
    72 S. Central Campus Drive, Room 3750, Salt Lake City, UT 84112, USA\\[0.4em]
    \textsuperscript{3}Department of Electrical and Computer Engineering, University of Utah,\\
    50 S. Central Campus Drive, Room 2110, Salt Lake City, UT 84112, USA
  }%
}
\date{May 4, 2026} 

\begin{document}

\maketitle

\begin{abstract}
Deep learning classifiers can identify the processing history of uranium ore concentrates from scanning electron microscopy (SEM) images with high accuracy, but in nuclear forensics a confident prediction is only useful if the model can recognize when a sample falls outside its experience, and morphological shifts typical of nuclear materials make this detection especially difficult. We apply Virtual-logit Matching (ViM), which combines class-specific logit information with feature-space deviations from the principal subspace of in-distribution data, to models trained to identify five \ensuremath{\mathrm{U}_{3}\mathrm{O}_{8}} precipitation routes. Evaluated on nuclear materials specific benchmarks spanning near-, moderate, and far-OOD shifts, ViM outperforms the prior k-NN density estimation approach across all dataset groups. We also introduce AveViM, a multi-view extension that aggregates virtual logits across multiple SEM magnifications of the same sample. On the hardest near-OOD shifts, AveViM raises AUROC to 95.0, compared with 91.6 for single-view ViM and 84.9 for k-NN. These results show that pairing class-boundary awareness with subspace-based feature analysis yields more reliable OOD detection, a key step toward trustworthy machine learning in nuclear forensics.

\end{abstract}

\section{Introduction}

Deep learning models have become highly capable image classifiers, enabling their deployment in increasingly complex real-world settings. These models share one key limitation: we assume that all the images a model will see belong to the same data distribution as the one it was trained on. When this assumption is incorrect, models may produce confident yet wrong predictions on these samples while giving no indication that something is wrong. Out-of-distribution (OOD) detection methods can be used to address this problem by flagging these samples for handling outside the model. 

In nuclear forensics, a failure like this could cause significant consequences if an unseen or new material is misclassified silently. As such, OOD detection methods are required for real-world deployment and use. The problem is made more difficult by the data produced by nuclear forensics analysis: uranium oxide compounds (UOCs) often exhibit visually similar morphologies across processing parameters, meaning OOD images may appear almost indistinguishable from in-distribution (ID) data. 

Many such methods have been proposed for use on natural images, such as Out-of-Distribution detector for Neural networks (ODIN) \cite{liang_enhancing_2020}, Energy \cite{liu_energy-based_2021}, or Virtual-logit Matching (ViM) \cite{wang_vim_2022}. Performance on natural images and their common test datasets can differ significantly from results on domain-specific datasets~\cite{gutbrod_openmibood_2025}, necessitating testing and development on near-task datasets.

Uncertainty quantification, which OOD detection is a part of, is important for model deployment in high-risk environments. \citet{nizinski_characterization_2022} introduced OOD detection to the nuclear forensics space, showing a Markov Chain Monte Carlo method, and \citet{ly_out--distribution_2025} improved OOD detection further with a k-NN density estimation method, also highlighting different types of OOD data that could appear in nuclear forensics tasks. We show that ViM provides improved OOD detection performance over k-NN when used for nuclear forensics (NFS) tasks. We also propose a multi-view extension of ViM that further improves the method when multiple magnifications of a material are used.

ViM is well-suited to this setting because rather than relying solely on classifier confidence, it identifies OOD samples based on deviations from the principal subspace of ID data. This complements class-boundary information making it effective at detecting the small distributional shifts common in nuclear forensics data.

Our contributions in this section are as follows.
\begin{itemize}
    \item We implement and benchmark ViM for OOD detection on nuclear forensics SEM data.
    \item We propose a multi-view extension of ViM using image transforms or multiple magnifications.
    \item We demonstrate improved performance over k-NN density estimation on the \citet{ly_out--distribution_2025} benchmark datasets
\end{itemize}

\subsection{Background and Related Work}

OOD detection is a well-studied problem in machine learning, with a large body of work developing scoring functions that can be applied post-hoc to any pre-trained classifier. Early work by \citet{hendrycks_baseline_2018} established the maximum softmax probability (MSP) as a simple yet effective baseline, noting that in-distribution samples tend to yield higher-confidence softmax outputs than OOD samples. \citet{liang_enhancing_2020} built on this with ODIN, showing that temperature scaling and small input perturbations could increase the separation between in- and out-of-distribution softmax scores without retraining. \citet{liu_energy-based_2021} proposed replacing the softmax confidence score with an energy score derived from the model logits, which is theoretically better aligned with input probability density and less prone to overconfidence on OOD inputs.

More recent methods have moved away from output-space scores toward feature-space methods. \citet{wang_vim_2022} proposed ViM, which identifies OOD samples as those whose embeddings fall outside the principal subspace of the in-distribution training data, combining this geometric signal with the classifier's class logits into a single score. This class of feature-space methods has shown strong performance on standard benchmarks, though performance on task-specific datasets can differ substantially from results on natural image benchmarks \cite{gutbrod_openmibood_2025}.

Nuclear forensics presents a particularly challenging OOD detection setting. The materials under study, UOCs, are visually similar across processing routes, meaning that OOD samples can be nearly indistinguishable from in-distribution samples at the feature level. This contrasts with standard OOD benchmarks, where out-of-distribution datasets are often visually very different from in-distribution data. \citet{nizinski_characterization_2022} first characterized this challenge in the NFS setting, demonstrating that CNN models trained on UOC morphology fail silently on shifted samples. \citet{ly_out--distribution_2025} formalized benchmark datasets for this problem and evaluated several post-hoc detection methods, finding that k-NN density estimation in embedding space outperformed output-based methods, including MSP, ODIN, and Energy, on near-OOD datasets.

Our work builds directly on \citet{ly_out--distribution_2025}, using similar benchmark datasets and the same evaluation protocol. We investigate whether ViM's combination of geometric and class-structure information provides further improvement over k-NN density estimation, and propose a multi-magnification extension that exploits the multi-scale imaging common in SEM workflows.

\section{Method}
This section presents a method for out-of-distribution (OOD) detection of nuclear materials. We discuss the proposed method, which implements the \citet{wang_vim_2022} Virtual Logit Matching (ViM) metric. We then discuss our modifications targeted at nuclear forensics problems and, finally, the existing methods used for comparison.

\subsection{Virtual Logit Matching (ViM)}

We approach this OOD detection task as an anomaly detection problem, identifying images that lie outside the feature space of in-distribution (ID) samples. It is generally thought that such ID samples occupy a low-dimensional manifold which we call the \emph{principal space}. We claim that OOD samples will fall outside this principal space, and that the extent of their deviation can serve as the OOD metric. 

The principal space is defined as the $D$-dimensional linear subspace spanned by the $D$ largest eigenvectors of the matrix $X^\top X$, where $X$ is the training (ID) data matrix. Let $\R \in \mathbb{R}^{N \times (N-D)}$ be the remaining $(D+1)$-th through $N$ eigenvectors, spanning the orthogonal component $P^\perp$. Any sample feature vector $x$ can be decomposed as $x = x^P + x^{P^\perp}$ where $x^{P^\perp} = \R\R^\top x$ is the component of $x$ outside the principal space. The residual measures how far $x$ deviates from the ID principal space and serves as the basis for our OOD score. We define it as 

\begin{equation}
    \mathrm{residual}(x) := \left| x^{P^\perp} \right| = \sqrt{x^\top \R\R^\top x}.
\end{equation}

Next, in order to add class information, we rescale the residual to align with the scale of the classifier's logits by the factor

\begin{equation}
    \alpha := \frac{\sum_{i=1}^{K} \max_{j=1,\ldots,C} \left\{ l^i_j \right\}}
                   {\sum_{i=1}^{K} \left\| x_i^{P^\perp} \right\|},
\end{equation}

where $C$ is the number of classes, $K$ is the number of training samples, and $l^i_j$ is the logit for the $i$-th sample and the $j$-th class. This computes the ratio of the maximum classification logit to the average virtual logit, scaling the virtual logit by the classifier's confidence across all classes, ensuring the virtual logit is comparable in magnitude to the class logits. We can now define the virtual logit as 

\begin{equation}
    l_0 := \alpha \left\| x^{P^\perp} \right\| = \alpha\sqrt{x^\top\R\R^\top x}
\end{equation}

We append the virtual logit to the class logits prior to softmax, explicitly incorporating class information into the final ``OOD-ness'' score. The final ViM score is
\begin{equation}
    \mathrm{ViM}(x) = \frac{e^{l_0}}
                          {\sum_{j=1}^{C} e^{l_j} + e^{l_0}}.
\end{equation}

We then use this score to judge the OOD-ness of a sample, rejecting it as OOD if the score is above some threshold $\tau$:
\begin{equation} \label{eq:vim_ood}
    H_\tau(\hat{x}) = \begin{cases} 1 & \mathrm{ViM}(\hat{x}) \leq \tau \\ 0 & \mathrm{otherwise}, \end{cases}
\end{equation}
where 1 denotes ID and 0 denotes OOD.

The threshold $\tau$ is dependent on the dataset and task and should be chosen to achieve a target false positive rate (FPR) on a given task. To show this method's performance without choosing a $\tau$, we will use two common threshold-independent evaluation metrics: true negative rate at 95\% true positive rate (TNR@95) and area under the receiver operating characteristic curve (AUROC). 

\subsection{Our Modifications}

Inspired by the success of the multi-magnification SimCLR method, we exploit multiple views of the same sample using either image transforms or multiple SEM magnifications. The goal of this is to incorporate more information about the sample's morphology into the virtual logit at each OOD-detection step. Explicitly, for each view in the set, we average over all the virtual logits prior to the softmax step, so that our new averaged virtual logit $\bar{l_0}$ is defined as
\begin{equation}
    \bar{l_0} := \frac{1}{M} \sum_{m=1}^{M} \alpha \sqrt{x_m^\top \R\R^\top x_m},
\end{equation}
where we have $M$ views and $x_m$ are the feature vectors of each view. We average the view logits prior to the softmax step, since softmax is a nonlinear operation, averaging post-softmax would not incorporate the multi-view information into a single score. The averaged virtual logit then replaces $\alpha\sqrt{x^\top \R\R^\top x}$ in the final ViM formula, so after softmax is applied, the multi-view score is  
\begin{equation}
    \mathrm{AveViM}(x) = \frac{e^{\bar{l_0}}}
                          {\sum_{i=1}^{C} e^{\bar{l_i}} + e^{\bar{l_0}}}.
\end{equation}

\subsection{CNN models used}

We will evaluate the OOD detection methods using multiple models, trained on the same \ensuremath{\mathrm{U}_{3}\mathrm{O}_{8}}-precipitation routes dataset. Each model is used as an encoder, extracting relevant information from the image-space input and mapping it to a high-dimensional latent space where our OOD detection methods will be applied. 

The first model is a standard supervised classifier model trained with cross-entropy loss. It will be referred to as CE (Cross-Entropy). We use a ResNet-50 encoder architecture and extract the embedding from the penultimate layer. Results from this model should be compared with those from the MISO model of \citet{ly_determining_2020}, as both models do not use any latent-space dispersion methods. 

The second model we use is a contrastively trained SimCLR encoder from \citet{johnson_improving_2024}. This encoder model was trained using a self-supervised learning framework to extract meaningful features from images. Then, a supervised fine-tuning step was used to train the output classifier layer. As with the CE model, we use the penultimate-layer embedding vector for our OOD detection methods. We refer to this model as SimCLR going forward. 

These methods together represent both supervised and self-supervised model regimes, and both are high-performers on nuclear forensics image tasks. We chose to focus on OOD detection methods that do not require model retraining or architectural changes, allowing for future encoder models to be swapped into the workflow. 

\subsection{Comparison Methods}

We compare ViM against three post-hoc OOD detection baselines. All methods are applied to the same penultimate-layer embeddings as ViM, and none require model retraining, allowing a trained encoder to be combined with additional components for downstream tasks and deployment. 

MSP \cite{hendrycks_baseline_2018} uses the maximum softmax output as a confidence score, assuming that in-distribution samples produce higher-confidence predictions than OOD samples. ODIN \cite{liang_enhancing_2020} extends this by applying temperature scaling and small gradient-based input perturbations to widen the gap between in- and out-of-distribution softmax scores, at the cost of a backward pass at inference time.

The primary baseline is the k-NN density estimation method of \citet{ly_out--distribution_2025}, which we aim to improve upon. It estimates embedding space density using weighted k-nearest neighbors, positing that OOD samples fall in low-density regions. As k-NN operates purely in the feature space, with no dependence on the classifier's output layer, it is agnostic to the class structure, a limitation that ViM is designed to address.

\subsection{Data}

To allow for direct comparison with \citet{ly_out--distribution_2025}, our models are trained on the same task: determining the precipitation route of \ensuremath{\mathrm{U}_{3}\mathrm{O}_{8}} given an SEM image of the sample. There are five precipitation routes in the in-distribution dataset: ADU, AUC, UH, SDU, and \ensuremath{\mathrm{UO}_{4}}. Training set images were captured by a Nova Nano SEM in secondary (SE) mode. More information about this materials synthesis can be found in \citet{schwerdt_uranium_2019}.

\begin{table}[htbp]
    \centering
    \caption{An overview of test datasets used in this study for evaluating OOD detection. * indicates single-magnification datasets only.}
    \resizebox{\linewidth}{!}{%
    \begin{tabular}{llp{7cm}l}
        \toprule
        Group & Name & Short description & Reference \\
        \midrule
        ID & \textit{Val} & \ensuremath{\mathrm{U}_{3}\mathrm{O}_{8}} calcinated from ADU, AUC, UH, SDU, and \ensuremath{\mathrm{UO}_{4}} precipitation routes & \cite{schwerdt_uranium_2019} \\
        \midrule
        & \textit{Time} & Same samples as ID but acquired at a different time period & \cite{ly_out--distribution_2025} \\
        A & \textit{Teneo} & Same samples as ID but acquired with FEI Teneo & \cite{ly_out--distribution_2025} \\
        & \textit{Mount} & Same samples as ID but undergone different SEM stub preparation & \cite{ly_out--distribution_2025} \\
        \midrule
        & \textit{\ensuremath{\mathrm{UO}_{3}}} & \ensuremath{\mathrm{UO}_{3}} synthesized from the same precipitation routes as ID & \cite{ly_out--distribution_2025} \\
        B & \textit{High-impurity} & \ensuremath{\mathrm{UO}_{2}} synthesized with high levels of magnesium and sodium impurities & \cite{ly_out--distribution_2025} \\
        & \textit{ADU from \ensuremath{\mathrm{UO}_{2}\mathrm{F}_{2}}}$^*$  & Uranium oxides produced from ADU precipitated out of \ensuremath{\mathrm{UO}_{2}\mathrm{F}_{2}}(aq.) & \cite{nizinski_identification_2023} \\
        \midrule
        & \textit{Dry \ensuremath{\mathrm{UO}_{2}\mathrm{F}_{2}}}$^*$  & Uranium oxides produced by evaporating \ensuremath{\mathrm{UO}_{2}\mathrm{F}_{2}} salts & \cite{nizinski_identification_2023} \\
        C & CIFAR-10$^*$ & Natural image dataset used as a sanity-check for very-far-OOD behavior & \cite{krizhevsky_learning_2009} \\
        \bottomrule
    \end{tabular}%
    }
    \label{tab:vim_datasets}
\end{table}

We replicate the OOD datasets presented in \citet{ly_out--distribution_2025} to judge our method, summarized in Table \ref{tab:vim_datasets}. The datasets are split into three groups. Group A has samples of the same material and synthesis routes, but under different imaging conditions. The first dataset contains images collected multiple years after the initial ID set. The second contains images captured by the FEI Teneo microscope. The third dataset used a different technique to mount the materials on the SEM stubs. These datasets are referred to as \textit{time}, \textit{teneo}, and \textit{mount} respectively \cite{ly_out--distribution_2025}. Group B contains datasets that share the same label space but differ in composition. The first contains \ensuremath{\mathrm{UO}_{3}} produced via one of the five precipitation routes \cite{schwerdt_uranium_2019}. The second contains images of \ensuremath{\mathrm{UO}_{2}} that contain high levels of impurities \cite{chalifoux_morphology_2024}. The third consists of samples produced from ADU precipitated out of \ensuremath{\mathrm{UO}_{2}\mathrm{F}_{2}}(aq.) solutions \cite{nizinski_identification_2023}. These are called \textit{\ensuremath{\mathrm{UO}_{3}}}, \textit{high-impurity}, and \textit{ADU from \ensuremath{\mathrm{UO}_{2}\mathrm{F}_{2}}}. Group C has images of a completely different material, content, or label space than the training set. The first set is images of uranium oxides produced by evaporating \ensuremath{\mathrm{UO}_{2}\mathrm{F}_{2}} salts, again from \cite{nizinski_identification_2023}. We call this dataset \textit{dry \ensuremath{\mathrm{UO}_{2}\mathrm{F}_{2}}}. In \citet{ly_out--distribution_2025}, images of \ensuremath{\mathrm{PuO}_{2}} were used for this set, but these images were unavailable for our analysis. Instead, we use CIFAR-10\cite{krizhevsky_learning_2009} as a check on very-far-OOD datasets.

For the AveViM method described above, we require ID and OOD datasets with multiple magnifications of each sample. The dataset from \citet{schwerdt_uranium_2019} was used in both \citet{ly_determining_2020} and \citet{johnson_improving_2024} and contains images of samples at 10,000x, 25,000x, 50,000x, and 100,000x magnifications. For OOD datasets, we used image metadata and tags to group multiple magnifications of each sample. CIFAR-10 and the two \ensuremath{\mathrm{UO}_{2}\mathrm{F}_{2}} datasets lacked multiple magnifications per sample, so we do not use them for multi-mag analysis; results for these datasets are reported for single-magnification ViM only.

\section{Results}

For all the OOD detection methods used in this work, we used the OpenOOD \cite{yang_openood_2022} testing framework implementations. This framework also does automatic hyperparameter scans, reducing the need for extra model runs. In all runs, k-NN found $K=5$ to be optimal, ViM found $D=256$, and AveViM found $D=256$ to be optimal.

\subsection{AUROC Results}

In Tables~\ref{tab:vim_auroc} and~\ref{tab:vim_tnr95} we report the AUROC and TNR\@95 scores of ViM on different OOD datasets. Group A datasets share the same label space and are the same material classes, but their imaging parameters have changed. Group B datasets are of a different material but with the same label space. Finally, Group C contains datasets of both different materials and different labels.

\begin{table}[htbp]
    \centering
    \caption{ViM AUROC metric for detection OOD samples across multiple datasets using embeddings from various models. Results are an average of three runs.}
    \label{tab:vim_auroc}
    \resizebox{\linewidth}{!}{%
    \begin{tabular}{lrrr rrr rr}
        \toprule
        & \multicolumn{3}{c}{A} & \multicolumn{3}{c}{B} & \multicolumn{2}{c}{C} \\
        \cmidrule(lr){2-4} \cmidrule(lr){5-7} \cmidrule(lr){8-9}
        Model & Teneo & Mount & Time & UO$_3$ & High-im. & \shortstack{ADU from\\\ensuremath{\mathrm{UO}_{2}\mathrm{F}_{2}}} & \shortstack{Dry\\\ensuremath{\mathrm{UO}_{2}\mathrm{F}_{2}}} & CIFAR10 \\
        \midrule
        CE     & 87.3 & 92.7 & 95.0 & 87.7 & 90.1 & 94.8 & 91.1 & 100 \\
        SimCLR & 88.1 & 93.3 & 93.4 & 93.1 & 91.1 & 94.9 & 98.3 & 99.4 \\
        \bottomrule
    \end{tabular}%
    }
\end{table}

\begin{table}[htbp]
    \centering
    \caption{ViM TNR@95 metric for detection of OOD samples across multiple datasets using embeddings from various models. Results are an average of three runs.}
    \label{tab:vim_tnr95}
    \resizebox{\linewidth}{!}{%
    \begin{tabular}{lcccccccc}
        \toprule
        \multirow{2}{*}{Model} & \multicolumn{3}{c}{A} & \multicolumn{3}{c}{B} & \multicolumn{2}{c}{C} \\
        \cmidrule(lr){2-4} \cmidrule(lr){5-7} \cmidrule(lr){8-9}
         & Teneo & Mount & Time & \ensuremath{\mathrm{UO}_{3}} & High-im. & \shortstack{ADU from\\\ensuremath{\mathrm{UO}_{2}\mathrm{F}_{2}}} & \shortstack{Dry\\\ensuremath{\mathrm{UO}_{2}\mathrm{F}_{2}}} & CIFAR10 \\
        \midrule
        CE     & 51.2 & 67.8 & 80.5 & 50.7 & 60.0 & 82.9 & 69.5 & 99.9 \\
        SimCLR & 35.1 & 74.2 & 76.4 & 73.7 & 61.1 & 81.0 & 93.5 & 97.8 \\
        \bottomrule
    \end{tabular}%
    }
\end{table}

In Table~\ref{tab:vim_method_comparison}, we compare ViM to other high-performing OOD detection methods: MSP, ODIN, and k-NN density estimation. In the table, we average AUROC across the datasets in each group. We see ViM come out as the top performer across all groups for both models. Notably, MSP is a strong competitor on far-OOD datasets (Group C), consistent with the pattern observed in \citet{ly_out--distribution_2025} where MSP outperforms Energy and ODIN on Group C datasets — likely because very far-OOD inputs produce near-uniform softmax outputs that MSP handles well even without feature-space information.

\begin{table}[htbp]
    \caption{Comparison against other OOD detection methods on various models. The average AUROC of each group is shown, with bold indicating best performance. Results are an average of three runs.}
    \label{tab:vim_method_comparison}
    \centering
    \resizebox{\linewidth}{!}{%
    \begin{tabular}{lcccccc}
        \toprule
        \multirow{2}{*}{Method} & \multicolumn{3}{c}{CE} & \multicolumn{3}{c}{SIMCLR} \\
        \cmidrule(lr){2-4} \cmidrule(lr){5-7}
         & Group A & Group B & Group C & Group A & Group B & Group C \\
        \midrule
        MSP \cite{hendrycks_baseline_2018}   & $83.8$  & $88.6$  & $97.47$ & $86.8$ & $86.7$ & $98.8$ \\
        ODIN \cite{liang_enhancing_2020}  & $85.7$  & $79.4$  & $66.6$ & $85.2$ & $90.5$ & $90.9$ \\
        k-NN \cite{ly_out--distribution_2025} & $91.2$ & $88.5$ & $92.0$ & $84.9$ & $83.2$ & $93.6$ \\
        \midrule
        ViM & $\mathbf{91.7}$ & $\mathbf{93.3}$ & $\mathbf{98.2}$ & $\mathbf{91.6}$ & $\mathbf{93.0}$ & $\mathbf{98.9}$ \\
        AveViM & $91.6$ & $92.9$ & $97.0$ & $88.7$ & $87.8$ & $97.7$ \\
        \bottomrule
    \end{tabular}%
    }
\end{table}

In Table~\ref{tab:vim_method_comparison}, AveViM uses only image transformations and shows no significant benefit over regular ViM, which is expected as simple transformations were used during encoder training, making these unlikely to significantly change the ViM virtual logit value. 

\subsection{AUROC Results --- Multi-Image}

In Table~\ref{tab:vim_multimag}, we apply AveViM to a dataset where multiple magnifications are available for each sample, using the four magnification levels (10,000x, 25,000x, 50,000x, and 100,000x) from \citet{schwerdt_uranium_2019}. Unlike the transform-based views in Table~\ref{tab:vim_method_comparison}, each magnification captures genuinely different structural information about the sample, providing more informative views for the averaging operation. In this setting, we observe improvement in performance over both k-NN and regular ViM across both models. For the CE model, Group A improves from 92.1 to 93.9, and for SimCLR, Group A improves from 91.6 to 95.0. We see this improvement most with the Group A datasets, indicating that the averaging operation is most useful when the OOD shift is subtle. We do not include Group C results here, as we did not have multiple magnifications available for those datasets. In this case, we fall back to random transformations creating views, and AUROC results are similar to those in Table~\ref{tab:vim_method_comparison}.

\begin{table}[htbp]
    \caption{Comparison against other OOD detection methods on various models using multiple magnifications. The average AUROC of each group is shown, with bold indicating best performance. Results are an average of three runs.}
    \label{tab:vim_multimag}
    \centering
    \begin{tabular}{lcccc}
        \toprule
        \multirow{2}{*}{Method} & \multicolumn{2}{c}{CE} & \multicolumn{2}{c}{SIMCLR} \\
        \cmidrule(lr){2-3} \cmidrule(lr){4-5}
         & Group A & Group B & Group A & Group B \\
        \midrule
        k-NN \cite{ly_out--distribution_2025} & $90.8$ & $90.4$ & $85.0$ & $86.7$ \\
        \midrule
        ViM & $92.1$ & $\mathbf{93.3}$ & $91.6$ & $92.9$  \\
        MultiMag AveViM & $\mathbf{93.9}$ & $93.0$ & $\mathbf{95.0}$ & $\mathbf{95.5}$  \\
        \bottomrule
    \end{tabular}
\end{table}


\begin{figure}[htbp]
    \centering
    \includegraphics[width=0.9\linewidth]{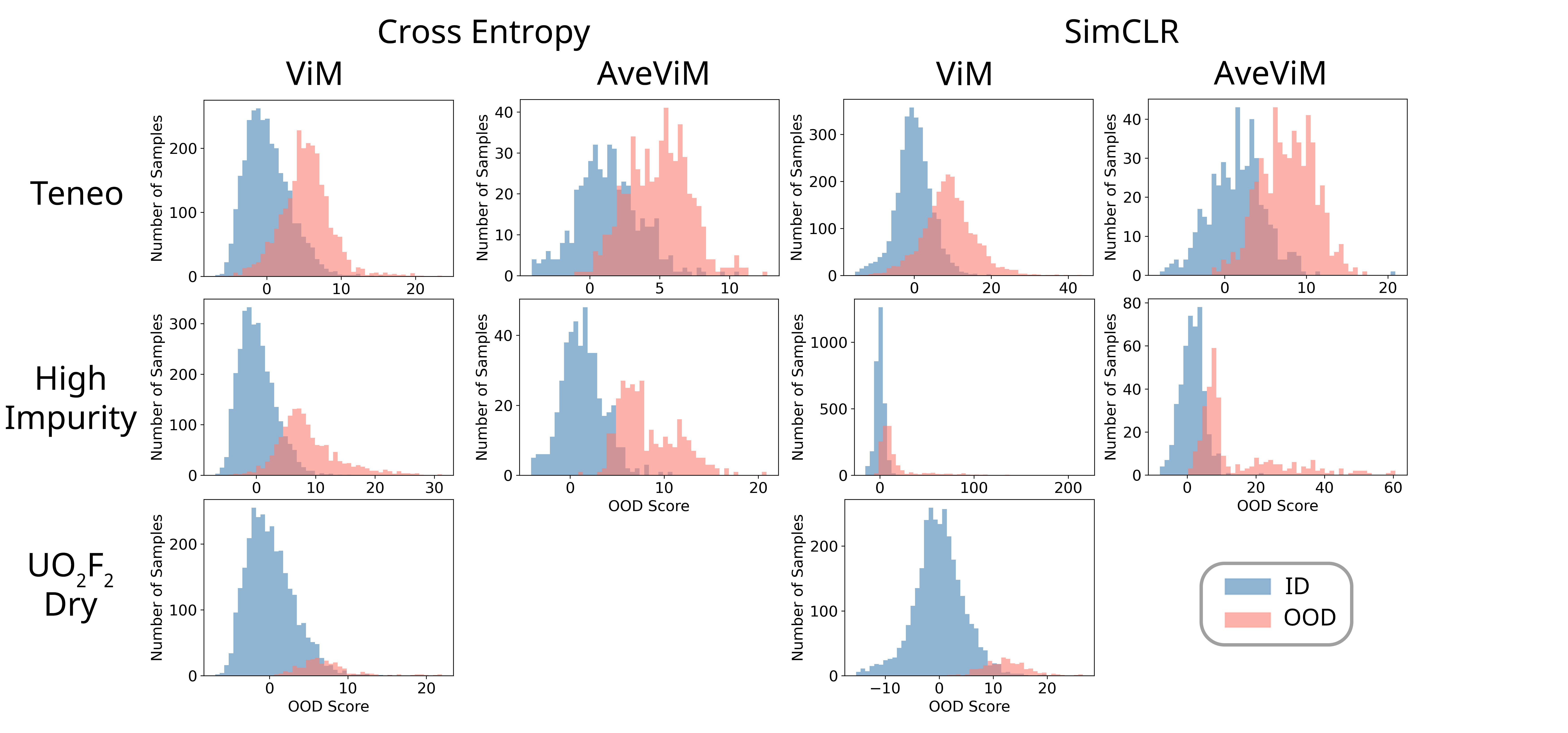}
    \caption{Histogram of ViM scores for ID (blue) and OOD (red) samples across
    representative datasets. Columns correspond to CE (leftmost two) and SimCLR (rightmost two) models.
    Rows show a hard near-OOD case (\textit{Teneo}, top) from group A, a medium case
    (\textit{high-impurity}, middle) from group B, and an easy far-OOD case
    (\textit{dry \ensuremath{\mathrm{UO}_{2}\mathrm{F}_{2}}}, bottom) from group C. Greater separation between distributions
    indicates better OOD detection performance. }
    \label{fig:vim_oodness_histograms}
\end{figure}

\section{Discussion}

In this section, we apply and extend ViM, an OOD detection method that outperforms existing methods when applied to nuclear forensics datasets. We reuse the datasets created by \citet{ly_out--distribution_2025} to evaluate performance across multiple types of data distribution shift that may be encountered during real-world analysis. In practice, $\tau$ should be chosen to achieve a target false-positive rate on a held-out ID validation set, balancing the cost of flagging valid samples against the risk of misclassifying OOD samples. The TNR@95 results provide a reference point: while correctly accepting 95\% of ID samples, ViM successfully rejects the majority of OOD samples across most dataset groups. We also present AveViM, a modification that incorporates multiple magnifications of a material sample to further improve discriminatory performance.

Both ViM and AveViM outperform existing methods across all dataset groups. This is attributable to ViM's class-structure awareness. By incorporating the classifier's logits alongside the principal-space residual, ViM can distinguish genuinely OOD samples from in-distribution samples that happen to lie far from the principal subspace due to natural intra-class variation. K-NN, by contrast, operates purely on embedding density with no knowledge of class boundaries, making it more susceptible to misclassifying in-distribution samples that happen to lie in sparser regions of the embedding space.

The transform-only version of AveViM did not improve performance over standard ViM, instead decreasing performance slightly. This is likely because image transforms do not substantially alter the penultimate-layer embedding, so averaging over multiple transformed views introduces noise without adding meaningful information. When we instead average over multiple magnifications, performance improves significantly over standard ViM. This is because each magnification captures genuinely different structural information about the sample: combining these views into the final virtual logit produces a more stable and discriminative estimate.

The ViM OOD metric is architecture-agnostic, and we demonstrate its effectiveness on both a supervised cross-entropy model and a self-supervised contrastively trained SimCLR encoder. We observe that the contrastive model provides a stronger embedding space for OOD detection, consistent with the expectation that contrastive training explicitly pushes dissimilar samples apart in latent space, which benefits distance- and subspace-based OOD methods like ViM as well as density-estimation methods like k-NN \cite{ly_out--distribution_2025}.

There are several limitations to this work. The multi-magnification AveViM requires an SEM to capture multiple magnifications of each sample, which may not always be practical in operational settings. Additionally, as in \citet{ly_out--distribution_2025}, our evaluation operates under fixed ID/OOD definitions in which the conditions of the in-distribution set are explicitly specified, and any sample that does not satisfy those conditions is treated as OOD. This limits generalizability to new types of distribution shifts. Finally, the optimal principal subspace dimensionality $D$ was selected via hyperparameter search on the test datasets, which may overestimate performance in real-world settings where the OOD set is unavailable. Future work could explore open-set recognition approaches, which not only detect OOD samples but also cluster them into groups, a potentially valuable capability for identifying unknown materials in nuclear forensics.

This work contributes a practical, post-hoc OOD detection approach that requires no model retraining and can be applied to any pre-trained encoder, making it straightforward to incorporate into existing nuclear forensics workflows as better encoder models are developed.

\bibliography{references}
\end{document}